\documentclass[twocolumn,letterpaper,10pt]{article}
\usepackage[letterpaper,margin=0.75in]{geometry} % tweak if needed
\usepackage[font=footnotesize]{caption}

\usepackage{titlesec}
\titleformat{\section}{\normalfont\fontsize{10}{12}\bfseries\uppercase}{\thesection}{1em}{}
\titleformat{\subsection}{\normalfont\fontsize{10}{12}\bfseries}{\thesubsection}{1em}{}
\titleformat{\subsubsection}{\normalfont\fontsize{10}{12}\itshape}{\thesubsubsection}{1em}{}

\renewenvironment{abstract}{
  \small\noindent\textbf{Abstract—}\ignorespaces
}{\par\bigskip}

\usepackage{etoolbox}
\patchcmd{\thebibliography}{\section*{\refname}}{\section*{\refname}\footnotesize}{}{}

\usepackage[utf8]{inputenc}
\usepackage{amsmath, amssymb}
\usepackage{graphicx}
\usepackage{authblk}
\usepackage{booktabs}
\usepackage{threeparttable}
\usepackage{lipsum}

\usepackage{algorithm}
\usepackage{algorithmic}
\usepackage{bbm}

\usepackage{url}

\title{Multi-Shift Consensus Distillation for Single-Model Inference}
\author[1]{Weichuang~Shao}
\author[2]{Iman~Yi Liao}
\author[3]{Tomas~Henrique~Bode~Maul}
\author[4]{Tissa~Chandesa}
\affil[1]{University of Nottingham Malaysia, Semenyih, Malaysia \\ \texttt{andyshao90@gmail.com}}
\affil[2]{University of Nottingham Malaysia, Semenyih, Malaysia \\ \texttt{Iman.Liao@nottingham.edu.my}}
\affil[3]{University of Nottingham Malaysia, Semenyih, Malaysia \\ \texttt{Tomas.Maul@nottingham.edu.my}}
\affil[4]{University of Nottingham Malaysia, Semenyih, Malaysia \\ \texttt{Tissa.Chandesa@nottingham.edu.my}}
\date{}

\begin{document}

\maketitle

\begin{abstract}
    Test-time adaptation (TTA) for DHAuDS typically adapts models independently to individual corruption categories, requiring multiple models for multi-category deployment. We propose Multi-Shift Consensus Distillation (MSCD), which exploits correspondence among differently corrupted versions of the same test samples. MSCD uses category-specific teachers, weighted teacher consensus, and knowledge distillation to produce a single student model for inference across all corruption categories. Across 24 settings involving three audio models and four DHAuDS benchmarks, MSCD improves over 'CoNMix-based TTA' in 22 settings, achieving a mean performance improvement of 4.03 percentage points. 
\end{abstract}

\vspace{1em}
\noindent\textbf{Keywords:} Deep Learning, Audio Classification, Test-Time Adaptation
\vspace{1em}

\section{Introduction}
Existing DHAuDS test-time adaptation (TTA) methods independently adapt models to individual corruption categories, requiring multiple adapted models for multi-category deployment~\cite{shao2025dhauds}. 
Similarly, on ImageNet-C and CIFAR-10/100-C~\cite{hendrycks2019benchmarking}, existing TTA methods~\cite{sun2020test,wang2021tent,Mirza_2022_CVPR,shin2024tta,ma2024improved} also have same problem. CoNMix~\cite{kumar2023conmix} operates in two modes: STDA for single-category adaptation and MTDA for multiple categories. Since MTDA performs worse than STDA, 'CoNMix-based TTA' utilizes STDA in DHAuDS~\cite{shao2025dhauds}.
% Existing DHAuDS TTA evaluations adapt a model to a particular distribution shift on DHAuDS benchmarks~\cite{shao2025dhauds}. Specifically, the original process for TENT~\cite{wang2021tent}, TTN~\cite{wang2021tent}, DUA\cite{Mirza_2022_CVPR}, L‑TTA\cite{shin2024tta}, and IST\cite{ma2024improved} is separately adapted for the different categories, such as snow, glass blur, and brightness, in ImageNet-C~\cite{hendrycks2019benchmarking} and CIFAR-10/100-C~\cite{hendrycks2019benchmarking}. 'CoNMix-based TTA' comes from CoNMix~\cite{kumar2023conmix}. CoNMix has two modes: STDA, which adapts to a single category, and MTDA, which adapts to multiple categories. Because the MTDA mode performs worse than the STDA mode in CoNMix, CoNMix-based TTA applies STDA in DHAuDS to achieve high performance for the audio classification task. However, DHAuDS exposes an additional challenge: multiple corruption categories may need to be handled within one deployment.

% Existing DHAuDS TTA evaluation adapts each corruption category independently, resulting in one adapted model per category. While this method achieves strong performance, it necessitates multiple adapted models, similar to MoE~\cite{shazeer2017outrageously,JMLR:v23:21-0998,lepikhin2020gshard}. This increases the number of models required for deployment across multiple corruption categories.

We propose \textbf{M}ulti-\textbf{S}hift \textbf{C}onsensus \textbf{D}istillation (MSCD), which exploits correspondence among differently corrupted versions of the same test samples. MSCD adapts category-specific teachers, reconciles their predictions through weighted consensus, and distills the resulting pseudo-labels into a single student model. 
% \textbf{M}ulti-\textbf{S}hift \textbf{C}onsensus \textbf{D}istillation (MSCD) exploits the fact that different corruption versions correspond to the same underlying sample. Category-specific teachers provide predictions, which are reconciled through weighted consensus and distilled into one student. Unlike the category-specific adaptation protocol used by previous TTAs~\cite{shao2025dhauds, wang2021tent, Mirza_2022_CVPR, shin2024tta, ma2024improved}, MSCD uses category-specific teachers only during adaptation and deploys a single student model for inference across all corruption categories. Thus, MSCD provides a single-model inference framework that handles multiple corruption categories without switching between category-specific models.

Unlike conventional multi-target adaptation, MSCD exploits correspondence among corrupted versions of the same samples to generate consensus pseudo-labels. Unlike ensemble inference, MSCD discards the teachers after adaptation and retains only a single student for deployment.

Our contributions are:
\begin{itemize}
    \item MSCD consolidates knowledge from category-specific teachers into a single model for inference across multiple corruption categories.
    % \item MSCD consolidates category-specific teachers into a single student model, reducing the number of models required across multiple corruption categories during inference.
    \item Experiments across 24 settings involving three audio models and four DHAuDS benchmarks, where MSCD improves over 'CoNMix-based TTA' in 22 settings, with a mean improvement of 4.03 percentage points.
    % \item MSCD outperforms 'CoNMix-based TTA', which is the strongest reported baseline in DHAuDS, in 22 of 24 evaluation settings, with a mean performance improvement of 0.0403 ± 0.0312 across the 24 experiments.
\end{itemize}
MSCD does not eliminate category-specific adaptation. Instead, it transfers knowledge from category-specific teachers into a single student model, which is retained for inference across multiple corruption categories.
% Thus, MSCD does not aim to eliminate category-specific adaptation; instead, it transfers the knowledge obtained from category-specific adaptation into a single model for subsequent multi-category inference.

\section{Methodology}\label{sec:methodology}
In the DHAuDS~\cite{shao2025dhauds} benchmarks, SC2-C, VS-C, and RS-C comprise \(N=7\) categories (WHN, PSH, ENSC, ENQ, TST, END1, and END2), whereas US8-C consists of \(N=4\) categories. Different category versions contain different contaminated versions of the same test samples (\(\{x^{(j)}|j\in B\}\)), where \(B\) indicates the batch size.
% In the DHAuDS benchmarks, SC2-C, VS-C, and RS-C comprise \)N=7\) categories (WHN, PSH, ENSC, ENQ, TST, END1, and END2), whereas US8-C consists of \)N=4\) categories. Different category versions contain different contaminated versions of the same test samples (\)\{x^{(j)}|j\in B\}\)), where \)B\) indicates the batch size.

In data preparation, MSCD requires correspondence supervision of corrupted test sets during adaptation. MSCD consists of teacher adaptation, teacher consensus, and knowledge distillation. Category-specific teachers generate pseudo-labels through consensus, which are used to train a single student with reweighted cross-entropy and contrastive distillation. BatchNorm calibration is applied during knowledge distillation.
% MSCD requires correspondence supervision of corrupted test sets during adaptation. It involves three stages: teacher adaptation, teacher consensus, and knowledge distillation, along with MSCD BatchNorm calibration, which occurs during the consensus and distillation stages. In teacher adaptation, MSCD trains separate teachers for each category in the DHAuDS benchmarks. Next, those teachers engage in a process called teacher consensus, where their predictions are iteratively reconciled through a consensus procedure. Finally, in knowledge distillation, those teachers provide their refined pseudo-labels to a single student, enabling the student model to learn to handle all corruptions within the DHAuDS benchmarks effectively.
After knowledge distillation, all category-specific teachers are discarded. Only the student model is retained for inference.
% After knowledge distillation, all teacher models are discarded. Only the student model is retained for inference. Consequently, regardless of the corruption category encountered during deployment, the same student model is used to generate predictions. This differs from category-specific TTA protocols in which a separately adapted model is required for each corruption category.

\begin{algorithm}[t]
    \footnotesize
    \caption{Teacher Consensus}\label{alg:teach_cons_dist}
    \begin{algorithmic}[1]
    \REQUIRE \(X_i\) is the set for the \(i\)-th teacher. \(\gamma\) is the learning rate. \(K\): maximum number of disagreeing teacher predictions selected for correction per underlying sample. \(Q\): maximum number of teachers updated in each consensus iteration. \(R\): the maximum number of iterations.
    \ENSURE \(f_i\) is the \(i\)-th teacher. \(L_{ce}\) is the cross-entropy loss. \(\mathcal{P}\) denotes the prediction set. \(C\) is the number of classes of sets. \(x_1^{(j)}, \ldots, x_i^{(j)}\) denote the samples that should yield the same prediction \(pl^{(j)}\) but come from teacher sets ranging from the 1st to the \(i\)-th. The \(\sigma(p^{(j)}_k)_c\) represents the predicted probability of class \(c\) for the sample \(x_k^{(j)}\).
    \STATE loading teachers \(\{f_i\}_{i=1}^N\)
    \STATE \(\mathcal{P} \leftarrow \phi\)
    \FOR{\(x^{(j)}_1,\cdots,x^{(j)}_i \leftarrow X_1, \cdots, X_i\)}
        \STATE \(p^{(j)}_1, \cdots, p^{(j)}_i \leftarrow f_1(x^{(j)}_1;\theta_1),\cdots,f_i(x^{(j)}_i;\theta_i)\)
        \STATE \(pl^{(j)} \leftarrow arg \underset{c\in\{1,\cdots,C\}}{max} \sum_i \sigma(p^{(j)}_i\cdot w_i)_c\) (see Eq.~\ref{eq:teach_pl})
        \STATE \(I \leftarrow \{i\}_{i=1}^N\)
        \FOR{\(k \leftarrow N\)}
            \IF{\(pl^{(j)}=arg \underset{c\in\{1,\cdots,C\}}{max} \{\sigma(p^{(j)}_k)_c\}\)}
            \STATE \(I \leftarrow I \backslash \{k\}\)
            \ENDIF
        \ENDFOR
        \IF{\(|I| > K\)}
            \STATE \(p \leftarrow \{\sigma(p^{(j)}_k)_{pl^{(j)}}|k\in I\}\)
            \STATE \(I \leftarrow \text{Sort}_p^{\uparrow}(I)\)
        \ENDIF
        \STATE \(\mathcal{P} \leftarrow \mathcal{P} \cup \{(x^{(j)}_i, pl^{(j)}, f_i)|i\in \text{Top}_K(I) \}\)
    \ENDFOR
    \STATE \(p \leftarrow \{|\{(x, pl, f)\in \mathcal{P} | f = f_i\}|/w_i\}_{i=1}^N\)
    \STATE \(\mathcal{F} \leftarrow \text{Sort}_{p}^{\downarrow}(\{f_i\}_{i=1}^N)\)
    \STATE \(\mathcal{P} \leftarrow \{(x,pl,f)\in\mathcal{P} |\tilde{f}\in \text{Top}_Q(\mathcal{F}), f=\tilde{f}\}\)
    \FOR{\((x, pl, f) \leftarrow \mathcal{P}\)}
        \STATE \(\theta \leftarrow \theta - \gamma \nabla L_{ce}(f(x; \theta), pl)\)
    \ENDFOR
    \STATE Repeat 2-23 until iteration \(R\) is reached
    \end{algorithmic}
\end{algorithm}
\subsection{Correspondence Supervision and Teacher Adaptation}
MSCD assumes that the adaptation data contain corresponding corrupted versions of the same test samples, without ground-truth class labels. Specifically, \textit{any sample within a given category consistently yields the same prediction as a specified sample from a different category, even if the exact prediction is unknown}. For each corruption category, we first train a teacher using 'CoNMix-based TTA'~\cite{shao2025dhauds,kumar2023conmix}. The resulting teachers are then refined through weighted consensus and used to generate pseudo-labels for a single student.
% \subsection{Correspondence Supervision}
% We assume that the adaptation data consist of multiple corrupted versions of the same underlying test samples. The correspondence between these versions is available during adaptation, but their ground-truth class labels are not. Thus, MSCD uses correspondence supervision rather than class-label supervision.

% Correspondence supervision aims to distinguish between different categories in the benchmark. These categories must be defined in such a way that \textit{any sample within a given category consistently yields the same prediction as a specified sample from a different category, even if the exact prediction is unknown}. 

% \subsection{Teacher Adaptation}
% The teacher adaptation method is the CoNMix-based TTA from DHAuDS~\cite{shao2025dhauds}. In the teacher adaptation stage, MSCD isolates different categories of the DHAuDS benchmarks and trains separate teachers for each category.

\begin{figure*}[t]
    \centering
    \includegraphics[width=0.8\linewidth]{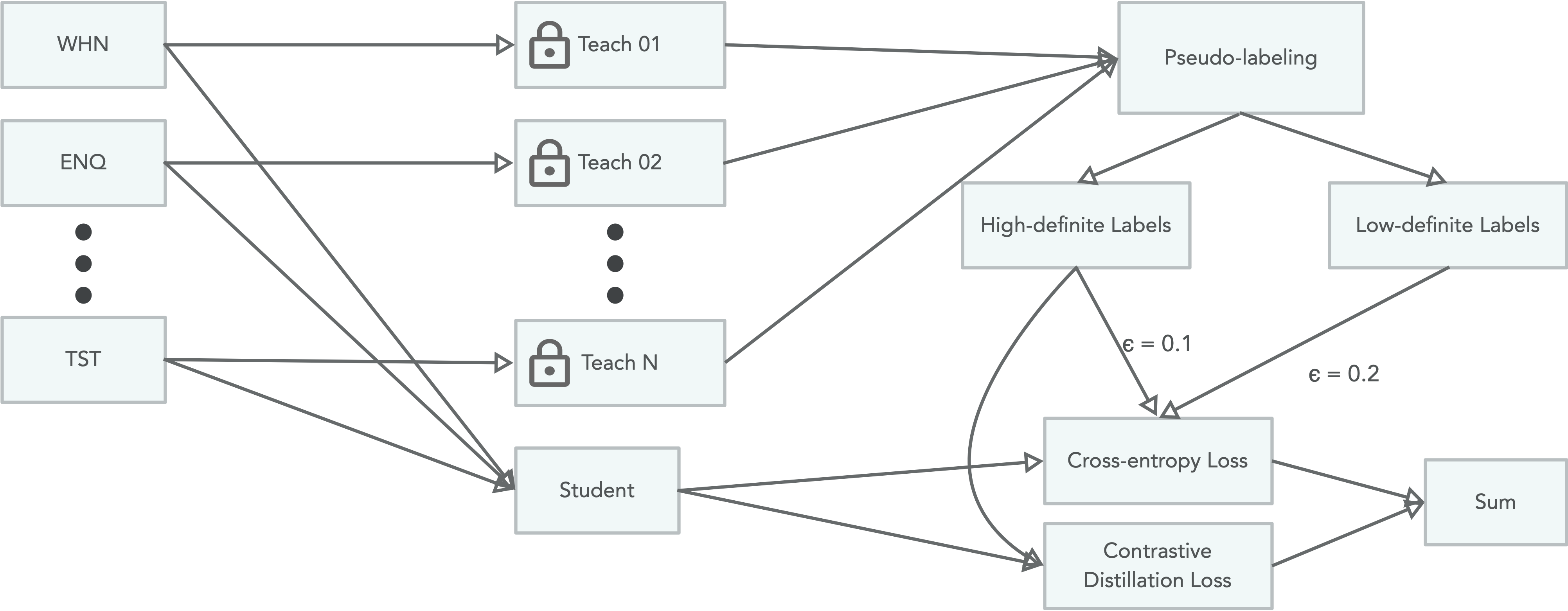}
    \caption{Knowledge Distillation Overview}
    \label{fig:kd}
\end{figure*}
\subsection{Teacher Consensus}
Teacher consensus exploits correspondence among corrupted versions of the same samples to identify and correct inconsistent teacher predictions before distillation. Unlike direct prediction aggregation, MSCD selectively updates teachers using uncertain disagreement samples, with correction priority determined by teacher reliability and disagreement frequency. In particular, in line 18 of Algorithm~\ref{alg:teach_cons_dist}, the correction priority is proportional to the number of selected disagreement samples assigned to each teacher and inversely proportional to its weight (\(w_i\)).
% Teacher consensus aims to identify and correct the inaccuracies in each teacher's predictions for the DHAuDS benchmarks. Approaches such as SPEL~\cite{ristea2021self}, MAML~\cite{finn2017model}, and Multi-task learning~\cite{sun2019meta} offer potential solutions to this problem, but they do not fully meet our requirements. Specifically, SPEL and MAML enhance performance across different models or meta-tasks; however, these models or tasks must share the same training and adaptation sets. Multi-task learning~\cite{sun2019meta} provides a multi-task negotiation protocol, but it requires access to the features and labels of the training set during adaptation. In contrast, the teachers then participate in a consensus procedure that identifies unreliable predictions and generates corrected pseudo-labels in teacher consensus.

\begin{equation}\label{eq:teach_pl}
    \text{pl}^{(j)} = \underset{c\in \{1,\cdots,C\}}{arg max} \sum_i^N \sigma(f_i(x^{(j)}_i;\theta_i)\cdot w_i)_c
\end{equation}
where \(C\) denotes the number of classes. \(\sigma(\cdot)=[\sigma(\cdot)_1,\cdots,\sigma(\cdot)_C]\) is softmax function. \(w_i\) denotes the \(i\)-th teacher weight; \(w_i > 0\). \(K\), \(Q\), \(R\), and \(w_i\) are manually assigned before adaptation and remain fixed throughout the consensus procedure.
% In Algorithm~\ref{alg:teach_cons_dist}, \)\{x^{(j)}_i | i \in N\}\) represents a corrupted set of the same test sample \)x^{(j)}\) where \)i\) is the category ID. Since \)\{x^{(j)}_i\}\) comes from the same sample, the predictions made should remain consistent. For each underlying sample, all teachers independently predict the class of their corresponding corrupted version. The weighted voting mechanism first produces a consensus pseudo-label. Teachers whose predictions disagree with the consensus are treated as failure candidates. Among these candidates, MSCD selects the \)K\) most uncertain predictions for correction and updates only the \)Q\) teachers with the highest correction priority. The procedure terminates after at most \)R\) iterations, where \)R\) is manually assigned.

% In terms of pseudo-labeling, MSCD uses a weighted election process that assigns a higher weight to higher-performing teachers for improved results. pl\)^{(j)}\) represents the pseudo-label for \)x^{(j)}_i\), as those samples are expected to have the same prediction.
% \begin{equation}\label{eq:teach_pl}
%     \text{pl}^{(j)} = \underset{c\in \{1,\cdots,C\}}{arg max} \sum_i^N \sigma(f_i(x^{(j)}_i;\theta_i)\cdot w_i)_c
% \end{equation}
% where \)C\) denotes the number of classes in the audio set. \)\sigma(\cdot)=[\sigma(\cdot)_1,\cdots,\sigma(\cdot)_C]\) is softmax function. \)w_i\) denotes the \)i\)-th teacher weight, which is manually assigned.

Approaches like SPEL~\cite{ristea2021self}, MAML~\cite{finn2017model}, and Meta-transfer learning~\cite{sun2019meta} offer potential solutions, but they require training sets during adaptation. In contrast, our approach does not.

\subsection{Knowledge Distillation}
The student is initialized using the labeled training set and subsequently adapted using teacher pseudo-labels. Its objective combines reweighted cross-entropy (\(\hat{L}_{ce}\)) and contrastive distillation (\(L_{cd}\)):
\begin{equation}\label{eq:student_loss}
    L_{st} = \hat{L}_{ce} + \lambda L_{cd}
\end{equation}
We use two-level label smoothing to reduce the influence of uncertain pseudo-labels without a memory bank, as in AdaContrast~\cite{chen2022contrastive}, or to compute the loss before reweighting, as in EATA~\cite{niu2022efficient}. The smoothing parameter is determined by the confidence of the weighted teacher consensus, as defined in Eq.~\ref{eq:tw_lv_smth}, Eq.~\ref{eq:smth_lb}, and Eq.~\ref{eq:reweight_cross_loss}.
% Knowledge distillation aims to create a single student model (\)f\)) that can effectively handle all categories within the DHAuDS benchmarks. First, we train the student model on labeled training sets. Subsequently, the student utilizes the pseudo-labels from the teachers (see Figure~\ref{fig:kd}), along with reweighted cross-entropy loss (\)\hat{L}_{ce}\)) and contrastive distillation loss (\)L_{cd}\)), to enhance its performance (refer to Eq.~\ref{eq:student_loss}). Unlike the teachers, who adapt to only one shift set, the student adapts to all shift sets.
% \begin{equation}\label{eq:student_loss}
%     L_{st} = \hat{L}_{ce} + \lambda L_{cd}
% \end{equation}
\begin{equation}\label{eq:tw_lv_smth}
    \epsilon^{(j)} = \begin{cases}
        0.1;& \text{for } \underset{c\in\{1,\cdots,C\}}{\space max} \sum_i^N \sigma(f_i \cdot w_i)_c > r_h \\
        0.2;& \text{otherwise}
    \end{cases}
\end{equation}
where \(r_h\) serves as a threshold distinguishing high- and low-confidence predictions. Eq.~\ref{eq:smth_lb} outlines our method for calculating smooth labels.
\begin{equation}\label{eq:smth_lb}
    s^{(j)} = (1-\epsilon^{(j)}) \sigma\big[\sum_i^N (f_i(x^{(j)}_i;\theta_i)\cdot w_i)\big] + \epsilon^{(j)}/C
\end{equation}
Finally, our reweighted cross-entropy loss is defined as follows:
\begin{equation}\label{eq:reweight_cross_loss}
    \hat{L}_{ce} = \frac{1}{B} \sum_i^N \sum_j^B -s^{(j)}\log{\sigma(f(x^{(j)}_i;\theta))}
\end{equation}
% Specifically, since pseudo-labels can lead to unreliable predictions during adaptation, we use a re-weighting strategy to reduce uncertainty. Two examples are AdaContrast~\cite{chen2022contrastive} and EATA~\cite{niu2022efficient}. AdaContrast employs a memory bank to correct predictions, but its effectiveness is limited by the bank size: a large bank incurs high memory costs, while a small one can hurt accuracy. EATA reduces the loss weight for high-entropy samples, but it requires calculating the loss before reweighting. In contrast, we use a \textbf{two-level smoothing parameter} (Eq.~\ref{eq:tw_lv_smth}) that simplifies the process, eliminating the need for a memory bank and avoiding loss calculation before reweighting (see Eq.~\ref{eq:reweight_cross_loss}).
% \begin{equation}\label{eq:tw_lv_smth}
%     \epsilon^{(j)} = \begin{cases}
%         0.1;& \text{for } \underset{c\in\{1,\cdots,C\}}{\space max} \sum_i^N \sigma(f_i \cdot w_i)_c > r_h \\
%         0.2;& \text{otherwise}
%     \end{cases}
% \end{equation}
% where \)r_h\) serves as a threshold distinguishing high- and low-confidence predictions. Eq.~\ref{eq:smth_lb} outlines our method for calculating smooth labels.
% \begin{equation}\label{eq:smth_lb}
%     s^{(j)} = (1-\epsilon^{(j)}) \sigma[\sum_i^N (f_i(x^{(j)}_i;\theta_i)\cdot w_i)] + \epsilon^{(j)}/C
% \end{equation}
% Finally, our reweighted cross-entropy loss is defined as follows:
% \begin{equation}\label{eq:reweight_cross_loss}
%     \hat{L}_{ce} = \frac{1}{B} \sum_i^N \sum_j^B -s^{(j)}\log{\sigma(f(x^{(j)}_i;\theta))}
% \end{equation}

Building on the contrastive learning loss and knowledge distillation techniques used in SSL-TTA~\cite{han2025test}, we developed a contrastive distillation loss (Eq.~\ref{eq:cont_dist_loss}). Compared with the original techniques in SSL-TTA, we add new high- or low-confidence prediction logic and a new distance formula \(D_{jk}\) for better cooperation with teacher consensus and the re-weighting strategy. Specifically, we only operate on the high-confidence predictions where \(\epsilon^{(j)} = 0.1\) (see Eq.~\ref{eq:marking}). For all high-confidence predictions, we combine them in pairs to generate tag \(\mathbbm{1}_{j,k}\) where \(j\neq k\).
\begin{equation}\label{eq:marking}
    \begin{split}
        & \mathbbm{1}_{j,k} = \\
        & \begin{cases}
        1; & \text{for pl}^{(j)} = \text{pl}^{(k)} \text{ and } \epsilon^{(j)}=\epsilon^{(k)}=0.1\\
        -1; & \text{for pl}^{(j)} \neq \text{pl}^{(k)} \text{ and } \epsilon^{(j)}=\epsilon^{(k)}=0.1\\
        0; & \text{otherwise}
    \end{cases}
    \end{split}
\end{equation}
Finally, our contrastive distillation loss (Eq.~\ref{eq:cont_dist_loss}) increases the relative probability of same-label pairs with smaller feature distances and different-label pairs with larger distances.
\begin{equation}\label{eq:cont_dist_loss}
    \begin{split}
        L_{cd} = & \sum_i^N \frac{1}{B} \sum^B_j \sum^B_k \frac{\mathbbm{1}_{j,k}}{\sum^B_{k'} |\mathbbm{1}_{j,k'}|} \times \log \frac{exp(D_{jk}/\tau)}{\sum^B_{k'} exp(D_{jk'}/\tau)}
    \end{split}
\end{equation}
where \(D_{jk}=||f(x^{(j)}_i;\theta) - f(x^{(k)}_i;\theta)||_2^2\), and \(0 < \tau \leq 2.0\).
% Inspired by the contrastive learning and knowledge distillation techniques used in SSL-TTA~\cite{han2025test}, we have developed a solution that is the contrastive distillation loss (Eq.~\ref{eq:cont_dist_loss}). Compared with the original techniques in SSL-TTA, we add new high- or low-confidence prediction logic and a new distance formula \)D_{jk}\) for better cooperation with teacher consensus and the re-weighting strategy. Specifically, we only operate on the high-definite predictions where \)\epsilon^{(j)} = 0.1\) (see Eq.~\ref{eq:marking}). For all high-definite predictions, we combine them in pairs to generate tag \)\mathbbm{1}_{j,k}\) where \)j\neq k\).
% \begin{equation}\label{eq:marking}
%     \begin{split}
%         & \mathbbm{1}_{j,k} = \\
%         & \begin{cases}
%         1; & \text{for pl}^{(j)} = \text{pl}^{(k)} \text{ and } \epsilon^{(j)}=\epsilon^{(k)}=0.1\\
%         -1; & \text{for pl}^{(j)} \neq \text{pl}^{(k)} \text{ and } \epsilon^{(j)}=\epsilon^{(k)}=0.1\\
%         0; & \text{otherwise}
%     \end{cases}
%     \end{split}
% \end{equation}
% Finally, our contrastive distillation loss is defined as follows:
% \begin{equation}\label{eq:cont_dist_loss}
%     \begin{split}
%         L_{cd} = & \sum_i^N \frac{1}{B} \sum^B_j \sum^B_k \frac{\mathbbm{1}_{j,k}}{\sum^B_{k'} |\mathbbm{1}_{j,k'}|} \times \log \frac{exp(D_{jk}/\tau)}{\sum^B_{k'} exp(D_{jk'}/\tau)}
%     \end{split}
% \end{equation}
% where \)D_{jk}=||f(x^{(j)}_i;\theta) - f(x^{(k)}_i;\theta)||_2^2\), \)0 < \tau \leq 2.0\), and \)j\neq k\). 

\begin{table*}
    \centering
    \caption{Performance comparison across different TTA methods}
    \label{tab:ov_perf}
    \begin{threeparttable}
    \footnotesize
    \begin{tabular}{lcc|cccccc}
        \toprule
        Model & BM & Level & No Adaptation & CoNMix-based TTA\tnote{1} & TENT\tnote{1,2} & TTN\tnote{1,2} & MSCD\tnote{1} & \(\Delta\)\tnote{2} \\ 
        \midrule
        AMAuT & SC2-C & L1 & \(.8289\pm.0000\) & \(.8888\pm.0018\) & \(.3180\pm.0001\downarrow\) & \(.8630\pm.0006\) & \textbf{.9317\(\pm\).0005} & \(+.0429\) \\
        HuBERT & SC2-C & L1 & \(.9259\pm.0000\) & \(.9513\pm.0006\) & N/A & N/A & \textbf{.9704\(\pm\).0003} & \(+.0191\) \\
        PANNs & SC2-C & L1 & \(.7478\pm.0000\) & \(.8090\pm.0007\) & \(.0388\pm.0001\downarrow\) & \(.2361\pm.0115\downarrow\) & \textbf{.8475\(\pm\).0004} & \(+.0385\) \\
        AMAuT & SC2-C & L2 & \(.8049\pm.0000\) & \(.8713\pm.0023\) & \(.3108\pm.0001\downarrow\) & \(.8371\pm.0010\) & \textbf{.9251\(\pm\).0006} & \(+.0538\) \\
        HuBERT & SC2-C & L2 & \(.9084\pm.0000\) & \(.9486\pm.0007\) & N/A & N/A & \textbf{.9704\(\pm\).0004} & \(+.0218\) \\
        PANNs & SC2-C & L2 & \(.7273\pm.0001\) & \(.7938\pm.0011\) & \(.0390\pm.0002\downarrow\) & \(.2347\pm.0136\downarrow\) & \textbf{.8303\(\pm\).0009} & \(+.0365\) \\
        \midrule
        AMAuT & VS-C & L1 & \(.7838\pm.0000\) & \(.8734\pm.0028\) & \(.8409\pm.0015\) & \(.8582\pm.0044\) & \textbf{.9009\(\pm\).0005} & \(+.0275\) \\
        HuBERT & VS-C & L1 & \(.7419\pm.0001\) & \(.9083\pm.0022\) & N/A & N/A & \textbf{.9202\(\pm\).0007} & \(+.0119\) \\
        PANNs & VS-C & L1 & \(.7972\pm.0000\) & \textbf{.8945\(\pm\).0011} & \(.7824\pm.0054\downarrow\) & \(.5917\pm.0066\downarrow\) & \(.8887\pm.0009\) & \(-.0058\) \\
        AMAuT & VS-C & L2 & \(.7767\pm.0001\) & \(.8668\pm.0027\) & \(.8356\pm.0017\) & \(.8506\pm.0025\) & \textbf{.8968\(\pm\).0005} & \(+.0300\) \\
        HuBERT & VS-C & L2 & \(.7401\pm.0001\) & \(.9051\pm.0021\) & N/A & N/A & \textbf{.9180\(\pm\).0002} & \(+.0129\) \\
        PANNs & VS-C & L2 & \(.7932\pm.0000\) & \textbf{.8904\(\pm\).0010} & \(.7741\pm.0049\downarrow\) & \(.5880\pm.0047\downarrow\) & \(.8864\pm.0005\) & \(-.0040\) \\
        \midrule
        AMAuT & RS-C & L1 & \(.7429\pm.0000\) & \(.8791\pm.0020\) & \(.4890\pm.0016\downarrow\) & \(.8781\pm.0011\) & \textbf{.9628\(\pm\).0035} & \(+.0837\) \\
        HuBERT & RS-C & L1 & \(.7559\pm.0000\) & \(.8703\pm.0010\) & N/A & N/A & \textbf{.9611\(\pm\).0023} & \(+.0908\) \\
        PANNs & RS-C & L1 & \(.8130\pm.0000\) & \(.9269\pm.0009\) & \(.5229\pm.0000\downarrow\) & \(.9096\pm.0031\) & \textbf{.9528\(\pm\).0019} & \(+.0259\)\\
        AMAuT & RS-C & L2 & \(.7359\pm.0000\) & \(.8803\pm.0017\) & \(.4872\pm.0020\downarrow\) & \(.8686\pm.0012\) & \textbf{.9666\(\pm\).0007} & \(+.0863\) \\
        HuBERT & RS-C & L2 & \(.7540\pm.0000\) & \(.8619\pm.0016\) & N/A & N/A & \textbf{.9477\(\pm\).0046} & \(+.0858\) \\
        PANNs & RS-C & L2 & \(.8069\pm.0000\) & \(.9209\pm.0013\) & \(.5234\pm.0000\downarrow\) & \(.9024\pm.0025\) & \textbf{.9509\(\pm\).0006} & \(+.0300\) \\
        \midrule
        AMAuT & US8-C & L1 & \(.5654\pm.0001\) & \(.6882\pm.0072\) & \(.4107\pm.0003\downarrow\) & \(.6568\pm.0052\) & \textbf{.7751\(\pm\).0017} & \(+.0869\) \\
        HuBERT & US8-C & L1 & \(.5539\pm.0000\) & \(.6758\pm.0128\) & N/A & N/A & \textbf{.7318\(\pm\).0039} & \(+.0056\) \\
        PANNs & US8-C & L1 & \(.7122\pm.0000\) & \(.8412\pm.0025\) & \(.5406\pm.0030\downarrow\) & \(.8134\pm.0053\) & \textbf{.8576\(\pm\).0007} & \(+.0164\) \\
        AMAuT & US8-C & L2 & \(.5594\pm.0000\) & \(.6760\pm.0070\) & \(.4004\pm.0002\downarrow\) & \(.6413\pm.0039\) & \textbf{.7596\(\pm\).0011} & \(+.0836\) \\
        HuBERT & US8-C & L2 & \(.5458\pm.0000\) & \(.6649\pm.0052\) & N/A & N/A & \textbf{.7279\(\pm\).0005} & \(+.0630\) \\
        PANNs & US8-C & L2 & \(.7078\pm.0000\) & \(.8321\pm.0028\) & \(.5325\pm.0025\downarrow\) & \(.8076\pm.0040\) & \textbf{.8559\(\pm\).0020} & \(+.0238\) \\
        \bottomrule
    \end{tabular}
    \scriptsize
    \begin{tablenotes}
        \item[1] The reported results for 'CoNMix-based TTA'~\cite{shao2025dhauds,kumar2023conmix}, TENT~\cite{wang2021tent}, and TTN~\cite{wang2021tent} are from DHAuDS~\cite{shao2025dhauds}, where models are adapted independently for each corruption category and performance is aggregated across categories. MSCD instead produces a single student model for inference across all categories within each benchmark.
        \item[2] The symbol \(\Delta\) indicates the mean performance difference from MSCD to 'CoNMix-based TTA' (\(\Delta=\mu_{MSCD} - \mu_{CoNMix}\)). The symbol \(\downarrow\) indicates lower performance than the 'No Adaptation' value.
    \end{tablenotes}
    \end{threeparttable}
    
    \vspace{1em}
    
    \caption{Ablation Study}
    \label{tab:ablation_study}
    % \hspace*{-1.2cm}
    \begin{threeparttable}
    \footnotesize
    \begin{tabular}{lcc|ccccc}
        \toprule
        Model & BM & Level & MSCD\tnote{1} & No TC\tnote{2} & No CD\tnote{2} & No BN\tnote{2} & No CE\tnote{2} \\
        \midrule
        AMAuT & SC2-C & L1 & \textbf{.9317\(\pm\).0005} & \(.9288\pm.0002\downarrow\) & \(.9306\pm.0003\downarrow\) & \(.9200\pm.0008\downarrow\) & \(.8709\pm.0007\downarrow\) \\
        HuBERT & SC2-C & L1 & \textbf{.9704\(\pm\).0003} & \(.9693\pm.0002\downarrow\) & \(.9701\pm.0002\downarrow\) & N/A & \(.9387\pm.0013\downarrow\) \\
        PANNs & SC2-C & L1 & \(.8475\pm.0004\) & \(.8449\pm.0006\downarrow\) & \textbf{.8481\(\pm\).0005} & \(.8165\pm.0027\downarrow\) & \(.7694\pm.0021\downarrow\) \\
        AMAuT & SC2-C & L2 & \textbf{.9251\(\pm\).0006} & \(.9203\pm.0001\downarrow\) & \(.9235\pm.0003\downarrow\) & \(.9101\pm.0008\downarrow\) & \(.8465\pm.0010\downarrow\) \\
        HuBERT & SC2-C & L2 & \textbf{.9704\(\pm\).0004} & \(.9676\pm.0002\downarrow\) & \(.9700\pm.0004\downarrow\) & N/A & \(.9244\pm.0019\downarrow\) \\
        PANNs & SC2-C & L2 & \(.8303\pm.0009\) & \(.8284\pm.0006\downarrow\) & \textbf{.8305\(\pm\).0010} & \(.7810\pm.0036\downarrow\) & \(.7499\pm.0009\downarrow\) \\
        \midrule
        AMAuT & VS-C & L1 & \(.9009\pm.0005\) & \textbf{.9016\(\pm\).0004} & \(.8995\pm.0005\downarrow\) & \(.8853\pm.0014\downarrow\) & \(.8628\pm.0020\downarrow\) \\
        HuBERT & VS-C & L1 & \(.9202\pm.0007\) & \textbf{.9211\(\pm\).0002} & \(.9198\pm.0004\downarrow\) & N/A & \(.9014\pm.0014\downarrow\) \\
        PANNs & VS-C & L1 & \textbf{.8887\(\pm\).0009} & \(.8879\pm.0005\downarrow\) & \(.8853\pm.0008\downarrow\) & \(.8137\pm.0029\downarrow\) & \(.8649\pm.0011\downarrow\) \\
        AMAuT & VS-C & L2 & \textbf{.8968\(\pm\).0005} & \(.8949\pm.0004\downarrow\) & \(.8951\pm.0004\downarrow\) & \(.8828\pm.0004\downarrow\) & \(.8583\pm.0026\downarrow\) \\
        HuBERT & VS-C & L2 & \textbf{.9180\(\pm\).0002} & \(.9170\pm.0003\downarrow\) & \(.9172\pm.0004\downarrow\) & N/A & \(.8971\pm.0005\downarrow\) \\
        PANNs & VS-C & L2 & \textbf{.8864\(\pm\).0005} & \(.8860\pm.0003\downarrow\) & \(.8827\pm.0010\downarrow\) & \(.8098\pm.0021\downarrow\) & \(.8597\pm.0013\downarrow\) \\
        \midrule
        AMAuT & RS-C & L1 & \(.9628\pm.0035\) & \(.9615\pm.0022\downarrow\) & \textbf{.9641\(\pm\).0015} & \(.9380\pm.0019\downarrow\) & \(.7442\pm.0029\downarrow\) \\
        HuBERT & RS-C & L1 & \textbf{.9611\(\pm\).0023} & \(.9590\pm.0018\downarrow\) & \(.9578\pm.0008\downarrow\) & N/A & \(.7448\pm.0009\downarrow\) \\
        PANNs & RS-C & L1 & \textbf{.9528\(\pm\).0019} & \(.9532\pm.0011\downarrow\) & \(.9533\pm.0009\) & \(.9012\pm.0016\downarrow\) & \(.8620\pm.0010\downarrow\) \\
        AMAuT & RS-C & L2 & \textbf{.9666\(\pm\).0007} & \(.9652\pm.0013\downarrow\) & \(.9658\pm.0008\downarrow\) & \(.9376\pm.0014\downarrow\) & \(.7662\pm.0041\downarrow\) \\
        HuBERT & RS-C & L2 & \(.9477\pm.0046\) & \textbf{.9514\(\pm\).0025} & \(.9409\pm.0044\downarrow\) & N/A & \(.7543\pm.0087\downarrow\) \\
        PANNs & RS-C & L2 & \textbf{.9509\(\pm\).0006} & \(.9483\pm.0021\downarrow\) & \(.9460\pm.0078\downarrow\) & \(.8983\pm.0017\downarrow\) & \(.8480\pm.0003\downarrow\) \\
        \midrule
        AMAuT & US8-C & L1 & \textbf{.7751\(\pm\).0017} & \(.7678\pm.0019\downarrow\) & \(.7700\pm.0018\downarrow\) & \(.6935\pm.0051\downarrow\) & \(.6452\pm.0053\downarrow\) \\
        HuBERT & US8-C & L1 & \(.7318\pm.0039\) & \textbf{.7428\(\pm\).0013} & \(.7329\pm.0052\) & N/A & \(.5818\pm.0028\downarrow\) \\
        PANNs & US8-C & L1 & \(.8576\pm.0007\) & \(.8573\pm.0012\downarrow\) & \textbf{.8588\(\pm\).0015} & \(.8082\pm.0032\downarrow\) & \(.8023\pm.0018\downarrow\) \\
        AMAuT & US8-C & L2 & \textbf{.7596\(\pm\).0011} & \(.7557\pm.0012\downarrow\) & \(.7544\pm.0041\downarrow\) & \(.6935\pm.0036\downarrow\) & \(.6420\pm.0067\downarrow\) \\
        HuBERT & US8-C & L2 & \(.7279\pm.0005\) & \textbf{.7370\(\pm\).0010} & \(.7270\pm.0020\downarrow\) & N/A & \(.5844\pm.0076\downarrow\) \\
        PANNs & US8-C & L2 & \textbf{.8559\(\pm\).0020} & \(.8524\pm.0015\downarrow\) & \(.8558\pm.0023\downarrow\) & \(.8023\pm.0016\downarrow\) & \(.7925\pm.0015\downarrow\) \\
        \bottomrule
    \end{tabular}
    \scriptsize
    \begin{tablenotes}
        \item[1] 'MSCD' follows the same process as in the 'MSCD' column of Table~\ref{tab:ov_perf}.
        \item[2]  'No TC' excludes the teacher consensus. 'No CD' excludes the \(L_{cd}\) in Eq.~\ref{eq:student_loss}. 'No BN' excludes BatchNorm calibration. 'No CE' excludes the \(\hat{L}_{ce}\) in Eq.~\ref{eq:student_loss}. The symbol \(\downarrow\) indicates lower performance than the 'MSCD' value.
        % 'CSA BN' adopts the BatchNorm calibration from CSA~\cite{schneider2020improving}. 'ONDA BN' leverages the BatchNorm calibration from ONDA~\cite{mancini2018kitting}.
    \end{tablenotes}
    \end{threeparttable}
\end{table*}

\subsection{MSCD BatchNorm Calibration}
BatchNorm architecture uses BatchNorm calibration to enhance performance during TTA~\cite{wang2021tent,mancini2018kitting,schneider2020improving}. Given that AMAuT~\cite{shao2025amaut} and PANNs~\cite{kong2020panns} have multiple BatchNorm layers, we can apply BatchNorm calibration to boost performance in the knowledge distillation stage.
% BatchNorm architecture is a well-known framework that can utilize BatchNorm calibration to enhance performance during TTA~\cite{wang2021tent,mancini2018kitting,schneider2020improving}. Since AMAuT and PANNs consist of multiple layers of BatchNorm, we can leverage BatchNorm calibration to further improve performance on the knowledge distillation stage. 

However, ONDA~\cite{mancini2018kitting} and CSA~\cite{schneider2020improving} BatchNorm calibration methods require a memory bank, increasing hardware demands and complexity. While TENT~\cite{wang2021tent} and TTN~\cite{wang2021tent} do not need a memory bank, DHAuDS~\cite{shao2025dhauds} suggested they might negatively impact optimization in audio classification TTA.
% However, ONDA~\cite{mancini2018kitting} and CSA~\cite{schneider2020improving} BatchNorm calibration methods require a memory bank, which increases hardware requirements and processing complexity. Although TENT~\cite{wang2021tent} and TTN~\cite{wang2021tent} also do not require a memory bank during BatchNorm calibration, DHAuDS~\cite{shao2025dhauds} argued that they may trigger negative optimization on audio classification TTA.

MSCD offers a straightforward BatchNorm calibration method for TTA on AMAuT and PANNs. In this approach, MSCD \textit{freezes} the mean (\(\mu\)) and variance (\(\sigma^2\)) of the BatchNorm while adapting the scale factor (\(\gamma\)) and shift factor (\(\beta\)) of the BatchNorm during knowledge distillation\footnote{The calculation of BatchNorm is: \(x = \gamma\cdot \frac{x - \mu}{\sqrt{\sigma^2 + \epsilon}} + \beta\)}. Unlike ONDA and CSA, the proposed calibration does not maintain historical BatchNorm statistics or a memory bank.

\section{Experiment}\label{sec:experiment}
\subsection{Experiment Design}
We evaluate MSCD on the three audio models (AMAuT~\cite{shao2025amaut}, HuBERT~\cite{hsu2021hubert}, and PANNs~\cite{kong2020panns}) and four DHAuDS benchmarks used in~\cite{shao2025dhauds}. Following DHAuDS, we report F1 score for US8-C, ROC-AUC for RS-C, and top-1 accuracy for the remaining benchmarks, all of which range from 0 to 1. All experiments use five random seeds (2026, 12345, 54321, 56789, and 98765).
% To illustrate the comparison with DHAuDS, we retest all models (AMAuT~\cite{shao2025amaut}, HuBERT~\cite{hsu2021hubert}, and PANNs~\cite{kong2020panns}) and all benchmarks (SC2-C, VS-C, RS-C, and US8-C) of DHAuDS~\cite{shao2025dhauds}. According to the definition of DHAuDS, four benchmarks use F1 score for US8-C, ROC-AUC for RS-C, and top-1 accuracy for the others.

% The performances of DHAuDS and MSCD differ significantly. MSCD utilizes a single student model capable of processing all corruption sets, while DHAuDS requires the processing of these sets through seven independent models.

% \subsection{Perfomrnace Evaluation}
% All experiments are conducted using five random seeds: 2026, 12345, 54321, 56789, and 98765, to compute the mean and standard deviation of performance.

\subsection{Experimental Results}
We follow the DHAuDS evaluation protocol. 'CoNMix-based TTA', TENT, and TTN adapt models independently per corruption category, whereas MSCD produces a single student for all categories within each benchmark. Thus, the comparison evaluates whether MSCD can achieve competitive performance with category-specific TTA while enabling single-model deployment.
% In Table~\ref{tab:ov_perf}, MSCD's performance is based on a consistent student model applied across all corruption sets. In contrast, the 'CoNMix-based TTA' results reported in DHAuDS are obtained by independently adapting models to each corruption category and aggregating their category-specific results.

As shown in Table~\ref{tab:ov_perf}, MSCD outperforms TENT and TTN in all available settings. As for 'CoNMix-based TTA', MSCD improves over it in 22 of 24 settings, with a mean performance improvement\footnote{The mean performance improvement is calculated as the mean and standard deviation of the 24 performance differences \(\Delta=\mu_{MSCD} - \mu_{CoNMix}\).} of \(4.03\pm3.12\) percentage points (mean \(\pm\) standard deviation). It also achieves a lower standard deviation in 19 settings. The two settings in which MSCD underperforms have differences of at most 0.58 percentage points.
% As shown in Table~\ref{tab:ov_perf}, MSCD outperforms 'No Adaptation', TENT, and TTN across all benchmarks. When compared to 'CoNMix-based TTA', MSCD exceeded it in 22 of 24 evaluation settings. Based on the data in the \)\Delta\) column, MSCD achieves a mean performance improvement\footnote{The mean performance improvement is calculated as the mean and standard deviation of the 24 performance differences \)\Delta=\mu_{MSCD} - \mu_{CoNMix}\).} of 0.0403 \)\pm\) 0.0312 (mean \)\pm\) standard deviation) over the 'CoNMix-based TTA' across 24 experiments. For the two indicators where MSCD lagged, the maximum difference was only 0.0058. Furthermore, MSCD has a smaller standard deviation than 'CoNMix-based TTA' in 19 of 24 evaluation settings. MSCD improves upon 'CoNMix-based TTA' in 22 of 24 evaluation settings, while replacing category-specific adapted models with a single student model.

\section{Ablation Study}
According to Section~\ref{sec:methodology}, MSCD comprises three components: \textit{teacher consensus}, \textit{knowledge distillation}, and \textit{MSCD BatchNorm calibration}. This section evaluates their impact: 'No TC' excludes teacher consensus, while 'No CD' and 'No CE' remove contrastive distillation and reweighted cross-entropy from Eq.~\ref{eq:student_loss}, respectively. 'No BN' omits MSCD BatchNorm calibration. All other components remain unchanged.
% According to the information from section~\ref{sec:methodology}, MSCD contains three original components: \textit{teacher consensus}, \textit{knowledge distillation}, and \textit{MSCD BatchNorm calibration}. In this section, we will assess the impact and significance of the three components: \emph{(1)} Teacher Consensus Ablation (No TC) - Instead of processing teacher consensus beforehand, we process knowledge distillation directly. \emph{(2)} Knowledge Distillation Ablation - Remove \)L_{cd}\) in Eq.~\ref{eq:student_loss} (No CD). Remove \)\hat{L}_{ce}\) in Eq.~\ref{eq:student_loss} (No CE). \emph{(3)} BatchNorm Calibration Ablation (No BN) - Without MSCD BatchNorm calibration to evaluate its contribution. In the ablation study, only augmentations related to the ablation study are changed; all other configurations remain unchanged during the experiments.

Table~\ref{tab:ablation_study} evaluates teacher consensus, contrastive distillation, MSCD BatchNorm calibration, and reweighted cross-entropy. Firstly, across 24 settings, MSCD achieves mean performance improvements of 4.36 \(\pm\) 2.39 and 9.35 \(\pm\) 6.56 percentage points over 'No BN' and 'No CE', respectively. In contrast, MSCD demonstrates mean performance improvements of 0.32 \(\pm\) 1.29 percentage points over 'No TC' and 0.15 \(\pm\) 0.23 percentage points over 'No CD'.
% Table~\ref{tab:ablation_study} displays the results of all ablation studies conducted on the MSCD across all benchmarks of DHAuDS. Firstly, across 24 experiments, MSCD achieves mean performance improvements of 0.0436 \)\pm\) 0.0239 and 0.0935 \)\pm\) 0.0656 over 'No BN' and 'No CE', respectively. In contrast, MSCD demonstrates mean performance improvements of 0.0032 \)\pm\) 0.0129 over 'No TC' and 0.0015 \)\pm\) 0.0023 over 'No CD'. Therefore, the effects of teacher consensus and contrastive distillation (\)L_{cd}\)) are relatively small and non-monotonic across settings.

MSCD achieves larger average gains from reweighted cross-entropy (\(\hat{L}_{ce}\)) and MSCD BatchNorm calibration than from teacher consensus and contrastive distillation (\(L_{cd}\)). Nevertheless, teacher consensus and contrastive distillation remain useful for reconciling predictions from corresponding corrupted samples and promoting representation consistency.
% Reweighted cross-entropy (\)\hat{L}_{ce}\)) and MSCD BatchNorm calibration provide the largest gains, while teacher consensus and contrastive distillation (\)L_{cd}\)) offer smaller, complementary improvements. This suggests that the principal benefit of MSCD arises from the combination of reliable pseudo-label generation and stable optimization, rather than from any individual distillation component.

\section{Conclusion} 
Existing DHAuDS TTA baselines independently adapt a model for each corruption category, whereas MSCD consolidates category-specific teachers into a single student model, eliminating the need to switch between category-specific models during inference across multiple corruption sets. MSCD improves over 'CoNMix-based TTA' in 22/24 settings, and surpasses TENT and TTN in all available settings. According to the ablation, MSCD BatchNorm calibration and reweighted cross-entropy contribute the most. However, MSCD requires correspondence among corrupted samples and multiple category-specific teachers during adaptation, which may limit its applicability to some real-world TTA scenarios.
% Existing DHAuDS TTA baselines independently adapt a model for each corruption category, whereas MSCD consolidates category-specific teachers into a single student model, eliminating the need to switch between category-specific models during inference across multiple corruption sets. MSCD improves over 'CoNMix-based TTA' in 22/24 settings. According to the ablation, MSCD BatchNorm calibration and reweighted cross-entropy contribute the most.

% \paragraph{Limitations.} MSCD assumes multiple corruption versions of the same sample can be linked during adaptation. While DHAuDS enables this correspondence, it may not be feasible in all real-world TTA scenarios. Thus, the current model is best suited for settings where shifted observations and their links can be identified during adaptation. Future research could explore automatic discovery of these correspondences. Moreover, although MSCD enables single-model inference, it still requires multiple category-specific teachers during the adaptation stage.

\section*{Acknowledgments}
The source code for MSCD is available on GitHub: \url{https://github.com/Andy-Shao/MSCD}. AI-assisted tools are used only for language improvement, with no other use.

\bibliographystyle{ieeetr}
\bibliography{reference}

@article{shao2025dhauds,
  title={DHAuDS: A Dynamic and Heterogeneous Audio Benchmark for Test-Time Adaptation},
  author={Shao, Weichuang and Liao, Iman Yi and Maul, Tomas Henrique Bode and Chandesa, Tissa},
  journal={arXiv preprint arXiv:2511.18421},
  year={2025}
}

@article{shao2025amaut,
  title={AMAuT: A Flexible and Efficient Multiview Audio Transformer Framework Trained from Scratch},
  author={Shao, Weichuang and Liao, Iman Yi and Maul, Tomas Henrique Bode and Chandesa, Tissa},
  journal={arXiv preprint arXiv:2510.19368},
  year={2025}
}

@article{hsu2021hubert,
  title={Hubert: Self-supervised speech representation learning by masked prediction of hidden units},
  author={Hsu, Wei-Ning and Bolte, Benjamin and Tsai, Yao-Hung Hubert and Lakhotia, Kushal and Salakhutdinov, Ruslan and Mohamed, Abdelrahman},
  journal={IEEE/ACM transactions on audio, speech, and language processing},
  volume={29},
  pages={3451--3460},
  year={2021},
  publisher={IEEE}
}

@article{kong2020panns,
  title={Panns: Large-scale pretrained audio neural networks for audio pattern recognition},
  author={Kong, Qiuqiang and Cao, Yin and Iqbal, Turab and Wang, Yuxuan and Wang, Wenwu and Plumbley, Mark D},
  journal={IEEE/ACM Transactions on Audio, Speech, and Language Processing},
  volume={28},
  pages={2880--2894},
  year={2020},
  publisher={IEEE}
}

@article{schneider2020improving,
  title={Improving robustness against common corruptions by covariate shift adaptation},
  author={Schneider, Steffen and Rusak, Evgenia and Eck, Luisa and Bringmann, Oliver and Brendel, Wieland and Bethge, Matthias},
  journal={Advances in neural information processing systems},
  volume={33},
  pages={11539--11551},
  year={2020}
}

@inproceedings{mancini2018kitting,
  title={Kitting in the wild through online domain adaptation},
  author={Mancini, Massimiliano and Karaoguz, Hakan and Ricci, Elisa and Jensfelt, Patric and Caputo, Barbara},
  booktitle={2018 IEEE/RSJ International Conference on Intelligent Robots and Systems (IROS)},
  pages={1103--1109},
  year={2018},
  organization={IEEE}
}

@inproceedings{wang2021tent,
  title={Tent: Fully Test-Time Adaptation by Entropy Minimization},
  author={Wang, Dequan and Shelhamer, Evan and Liu, Shaoteng and Olshausen, Bruno and Darrell, Trevor},
  booktitle={International Conference on Learning Representations},
  year={2021},
  url={https://openreview.net/forum?id=uXl3bZLkr3c}
}

@article{ristea2021self,
  title={Self-paced ensemble learning for speech and audio classification},
  author={Ristea, Nicolae-Catalin and Ionescu, Radu Tudor},
  journal={arXiv preprint arXiv:2103.11988},
  year={2021}
}

@inproceedings{finn2017model,
  title={Model-agnostic meta-learning for fast adaptation of deep networks},
  author={Finn, Chelsea and Abbeel, Pieter and Levine, Sergey},
  booktitle={International conference on machine learning},
  pages={1126--1135},
  year={2017},
  organization={PMLR}
}

@inproceedings{sun2019meta,
  title={Meta-transfer learning for few-shot learning},
  author={Sun, Qianru and Liu, Yaoyao and Chua, Tat-Seng and Schiele, Bernt},
  booktitle={Proceedings of the IEEE/CVF conference on computer vision and pattern recognition},
  pages={403--412},
  year={2019}
}

@article{han2025test,
  title={When test-time adaptation meets self-supervised models},
  author={Han, Jisu and Park, Jihee and Han, Dongyoon and Hwang, Wonjun},
  journal={arXiv preprint arXiv:2506.23529},
  year={2025}
}

@inproceedings{chen2022contrastive,
  title={Contrastive test-time adaptation},
  author={Chen, Dian and Wang, Dequan and Darrell, Trevor and Ebrahimi, Sayna},
  booktitle={Proceedings of the IEEE/CVF Conference on Computer Vision and Pattern Recognition},
  pages={295--305},
  year={2022}
}

@inproceedings{niu2022efficient,
  title={Efficient test-time model adaptation without forgetting},
  author={Niu, Shuaicheng and Wu, Jiaxiang and Zhang, Yifan and Chen, Yaofo and Zheng, Shijian and Zhao, Peilin and Tan, Mingkui},
  booktitle={International conference on machine learning},
  pages={16888--16905},
  year={2022},
  organization={PMLR}
}

@inproceedings{kumar2023conmix,
  title={Conmix for source-free single and multi-target domain adaptation},
  author={Kumar, Vikash and Lal, Rohit and Patil, Himanshu and Chakraborty, Anirban},
  booktitle={Proceedings of the IEEE/CVF Winter Conference on Applications of Computer Vision},
  pages={4178--4188},
  year={2023}
}

@article{hendrycks2019benchmarking,
  title={Benchmarking neural network robustness to common corruptions and perturbations},
  author={Hendrycks, Dan and Dietterich, Thomas},
  journal={arXiv preprint arXiv:1903.12261},
  year={2019}
}

@InProceedings{Mirza_2022_CVPR,
    author    = {Mirza, M. Jehanzeb and Micorek, Jakub and Possegger, Horst and Bischof, Horst},
    title     = {The Norm Must Go On: Dynamic Unsupervised Domain Adaptation by Normalization},
    booktitle = {Proceedings of the IEEE/CVF Conference on Computer Vision and Pattern Recognition (CVPR)},
    month     = {June},
    year      = {2022},
    pages     = {14765-14775}
}

@article{shin2024tta,
  title={L-TTA: Lightweight Test-Time Adaptation Using a Versatile Stem Layer},
  author={Shin, Jin and Kim, Hyun},
  journal={Advances in Neural Information Processing Systems},
  volume={37},
  pages={39325--39349},
  year={2024}
}

@inproceedings{ma2024improved,
  title={Improved self-training for test-time adaptation},
  author={Ma, Jing},
  booktitle={Proceedings of the IEEE/CVF Conference on Computer Vision and Pattern Recognition},
  pages={23701--23710},
  year={2024}
}

@inproceedings{sun2020test,
  title={Test-time training with self-supervision for generalization under distribution shifts},
  author={Sun, Yu and Wang, Xiaolong and Liu, Zhuang and Miller, John and Efros, Alexei and Hardt, Moritz},
  booktitle={International conference on machine learning},
  pages={9229--9248},
  year={2020},
  organization={PMLR}
}

\appendix
\section{Third-party BatchNorm Calibration}
The CSA~\cite{schneider2020improving} adjusts the shift adaptation time mean (\(\hat{\mu}\)) and standard deviation (\(\hat{\sigma}\)) based on the training time mean (\(\mu\)) and standard deviation (\(\sigma\)) (see Eq.~\ref{eq:schneider_improve}).
\begin{equation}\label{eq:schneider_improve}
    \begin{split}
        \hat{\mu}_t &= \frac{\phi}{\phi+B}\mu + \frac{B}{\phi+B}\hat{\mu}_{t-1} \\
        \hat{\sigma}^2_t &= \frac{\phi}{\phi+B}\sigma^2 + \frac{B}{\phi+B}\hat{\sigma}^2_{t-1}
    \end{split}
\end{equation}
where \(\phi\in[8,128]\) when \(B < 32\) (see~\cite{schneider2020improving}). Furthermore, ONDA~\cite{mancini2018kitting} does not utilize the training time mean and standard deviation, as it merely adjusts the mean and standard deviation based on previous values (see Eq.~\ref{eq:mancini_kit}).
\begin{equation}\label{eq:mancini_kit}
    \begin{split}
        \hat{\mu}_t &= \rho\cdot\hat{\mu}_t + (1-\rho) \hat{\mu}_{t-1} \\
        \hat{\sigma}^2_t &= \rho\frac{B}{B-1}\hat{\sigma}^2_t + (1-\rho)\hat{\sigma}^2_{t-1}
    \end{split}
\end{equation}

\end{document}